%% file: main.tex
\documentclass[conference]{IEEEtran}
\usepackage[T1]{fontenc}
\usepackage{amsmath,amssymb,graphicx,booktabs,array,tikz,url,xcolor}
\usetikzlibrary{positioning,arrows.meta,calc,backgrounds,fit}
\usepackage[hidelinks]{hyperref}
\usepackage{balance}
\newcolumntype{L}[1]{>{\raggedright\arraybackslash}p{#1}}
\definecolor{teal}{HTML}{168B80}
\definecolor{navy}{HTML}{355A91}
\definecolor{ink}{HTML}{26343D}
\title{Bernstein Shape Maps for Smooth Soft-Robot Planning with Continuous Clearance Bounds}
\author{\IEEEauthorblockN{Jahan Zeb Gul}
\IEEEauthorblockA{Department of Electronic Engineering\\
Maynooth University, Ireland}}
\begin{document}
\setlength{\parindent}{0pt}
\bstctlcite{BSTcontrol}
\maketitle
\thispagestyle{plain}
\input{abstract}
\linespread{0.98}\selectfont
\brokenpenalty=10000
\setlength{\abovedisplayskip}{6pt plus 1pt minus 1pt}
\setlength{\belowdisplayskip}{6pt plus 1pt minus 1pt}
\setlength{\abovedisplayshortskip}{3pt plus 1pt minus 1pt}
\setlength{\belowdisplayshortskip}{4pt plus 1pt minus 1pt}
\input{introduction}
\input{related}

\input{method}
\input{results}
\input{discussion}
\input{conclusion}
\input{acknowledgment}
\bibliographystyle{IEEEtran}
\bibliography{references}
\end{document}

%% file: abstract.tex
\begin{abstract}
Discrete collision checks can miss contact during a soft robot's motion.
We couple a fitted tensor Bernstein shape map with smooth activation planning
and an interval bound over continuous time and every segment of its predicted
polygonal body. Coefficient differences bound shape derivatives; temporal
control hulls and subdivision bound swept motion. The independently fitted
map predicts 100 centerline nodes from three activations. A degree-11 temporal
polynomial imposes zero endpoint velocity and acceleration, giving commands
that join constant holds with $C^2$ continuity.
On 20,000 held-out archive
configurations, coordinate RMSE is 0.0112 mm. Across 96 generated evaluation
scenes, refinement reduces median paired jerk by 49.66\% relative to the same
unrefined polynomial (95\% bootstrap interval 47.70--51.76\%) and removes
28 sampled collisions. A waypoint-preserving $C^2$ spline has no sampled
collisions but misses the 0.5 mm clearance target in five scenes. The interval
rule accepts all 96 refined candidates. Margin/depth tests distinguish
candidate clearance from bound conservatism. A separate 96-query bank tests
held-out endpoint connections.
Median end-to-end sequential planning takes 2.00 s (p95 2.13 s), placing the
method in the offline or quasi-static planning regime.
The condition covers the learned static polygon. Physical safety requires
additional bounds on geometry, radius and tracking error.
\end{abstract}

%% file: introduction.tex
\section{Introduction}
A soft manipulator can clear an obstacle at its tip while another part of its
body makes contact. Shape planning must account for the body swept
between successive commands. Trunk-inspired arms can bend and twist through
selective fiber activation~\cite{arms}, and active-filament models connect
actuation architecture to these deformations~\cite{trunk}. These geometric
capabilities create a planning problem even before dynamics and contact forces
are considered.

Available representations address different parts of this problem. Strain-based
models describe distributed deformation~\cite{gvs}; their analytical derivatives
support mechanical computation~\cite{derivatives}. Learned shape maps support
whole-body task functions without a separate inverse model~\cite{veiloperator}.
Shape-space graphs use a library of feasible shapes to route around
obstacles~\cite{veilgraph}. A continuous shape interface, however, does not by
itself bound clearance over a continuous activation trajectory.

We ask whether one learned representation can support differentiable planning
and an explicit bound on its predicted swept body. The proposed representation
uses a tensor Bernstein map from three activations to 100 centerline nodes.
Its coefficient differences give global bounds on each partial derivative.
A second Bernstein polynomial describes activation over time. Subdividing this
trajectory tightens its activation enclosure until the predicted body can be
accepted or the check reaches its budget. This approach builds on conservative
subdivision for continuous collision constraints~\cite{subdivision} and the
separation between candidate generation and safety filtering~\cite{filter}.

The contribution is a shape-map-specific enclosure coupled to bounded smooth
trajectory refinement. We derive the whole-body bound and measure its cost.
We fit the map from scratch using the external 100,000-configuration archive
released by Veil~\cite{veiloperator,veilgraph}. The dataset is
the only component imported from their implementations; model fitting, data
splitting, roadmap construction and refinement are independently implemented.
We compare refinement against its unrefined polynomial initialization and
against a $C^2$ spline through the same roadmap waypoints. Linear and
stop-at-node quintic execution provide additional timing comparisons.
Sampled and interval acceptance are tested on the same candidates.
The claim concerns commanded activation and learned geometry; hardware
safety requires further evidence.

%% file: related.tex
\section{Related Work}
Armanini et al.~\cite{modelreview} classify soft-robot representations.
Reduced finite-element models support contact-aware control~\cite{mor};
strain parameterizations reduce mechanical coordinates~\cite{synergies}, and
adiabatic spectral submanifolds support reduced dynamics~\cite{assm}.
Physical shape/force feedback~\cite{precise}, contact detection~\cite{sensing}
and learned residual physics~\cite{residual} address effects absent from
our static archive.

Neural operators learn maps between function spaces~\cite{neuraloperator},
supporting simulation and design~\cite{opreview}. Our finite tensor polynomial
instead exposes coefficient-derived shape bounds. Probabilistic roadmaps
separate connectivity from obstacle queries~\cite{prm}. CHOMP combines
smoothness and collision objectives~\cite{chomp}, and sequential convex
optimization incorporates continuous collision checking~\cite{trajopt}.
Conservative motion estimates and subdivision already address continuous
collision constraints~\cite{subdivision}; those principles are not new here.

Shape-space graphs route through library geometry~\cite{veilgraph}, while
neural CLIK composes learned shape and task maps~\cite{veiloperator}.
Barrier/Lyapunov formulations address dynamic soft-robot contact~\cite{wong}.
GPU motion generation also couples planning and perception~\cite{gmapp}.
Table~\ref{tab:sota} compares reported capabilities without ranking incompatible
robots or treating missing reports as impossibility results.
\input{sota_table}

%% file: sota_table.tex
\begin{table*}[t]
\centering
\caption{Qualitative comparison with related planning formulations.
NR: not reported in the cited formulation. Comparisons reflect reported
modeling, collision handling, and continuity capabilities.}
\label{tab:sota}
\small
\setlength{\tabcolsep}{4pt}
\renewcommand{\arraystretch}{1.08}
\begin{tabular}{@{}L{3.65cm}L{3.35cm}L{3.85cm}L{2.35cm}L{3.05cm}@{}}
\toprule
Study & Shape / state model & Collision or contact treatment & $C^2$ command to holds & Evidence relevant to this comparison\\
\midrule
Mathew et al., IJRR 2026~\cite{derivatives} & Differentiable soft--rigid mechanics & Contact-load derivatives; planning rule NR & NR & Mechanical simulation\\
Veil et al., RA-L 2026~\cite{veiloperator} & Neural continuous-shape interface & Task-map CLIK; obstacle rule NR & NR & Static-shape control simulations\\
Veil et al., RA-L 2026~\cite{veilgraph} & Library of static centerlines & Nodes and sampled shape-edge sweeps & NR; geometric routes & Static simulation\\
Zhang et al., T-RO 2024~\cite{subdivision} & General articulated robot model & Conservative continuous-time subdivision & NR in this endpoint form & Robot-arm / UAV simulations\\
Alkayas et al., T-RO 2025~\cite{synergies} & Reduced coupled strain basis & Collision-acceptance rule NR & NR & Simulation; physical shape estimation\\
Huang et al., T-RO 2024~\cite{precise} & Hermite shape / force estimation & Feedback under uncertain contact & NR & Physical robot experiments\\
Wong et al., RA-L 2025~\cite{wong} & Dynamic piecewise-strain model & High-order barrier / Lyapunov constraints, contact forces & NR & Dynamic simulation\\
\textbf{This study} & Independently fitted Bernstein shape map & Time-interval enclosure of the entire predicted polygon & Yes, algebraic endpoint constraints & Static archive and surrogate rollouts; no hardware\\
\bottomrule
\end{tabular}
\end{table*}

%% file: method.tex
\section{Method}
\subsection{Learned shape representation}
Let $u\in\mathcal U=[-1.67,0]^3$ be activation and $r_j(u)\in\mathbb R^3$
the position of node $j$, for $j=1,\ldots,100$. Neighboring nodes define a
polygonal centerline. We approximate these positions using
\begin{equation}
\widehat r_j(u)=\sum_{a,b,c=0}^{d}B_{a,d}(x_1)B_{b,d}(x_2)B_{c,d}(x_3)A_{abc,j},
\label{eq:shape}
\end{equation}
where $x_k=(u_k+1.67)/1.67$, $B_{a,d}(x)={d\choose a}x^a(1-x)^{d-a}$,
and $A_{abc,j}$ is a three-dimensional coefficient. The basis is nonnegative
and sums to one on $\mathcal U$. We fit $A$ by ridge least squares in FP64.
The ridge is $10^{-10}$ times the mean diagonal of the design Gram matrix.
Validation RMSE selects $d$ from $\{3,4,5,6\}$. The selected degree uses 343
features and 102,900 scalar coefficients.

\begin{figure*}[t]
\centering\input{figures/concept_tikz}
\caption{\textbf{Overview of the planning pipeline.}
Offline Bernstein shape-map fitting, $C^2$ trajectory initialization from a
roadmap and clearance refinement, and continuous interval verification of
predicted collision-free motion.}
\label{fig:pipeline}
\end{figure*}
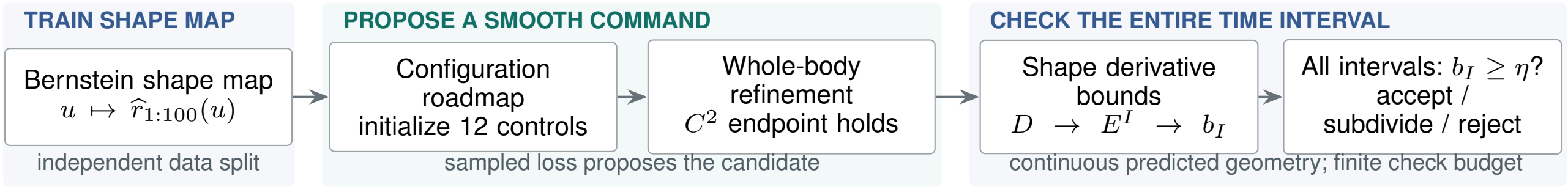

All internal lengths are in metres. For a sphere with center $p$ and radius
$a$, predicted tube clearance is
\begin{equation}
\widehat c(u)=\min_{j<100}\operatorname{dist}\bigl(p,[\widehat r_j(u),\widehat r_{j+1}(u)]\bigr)-a-\rho,
\label{eq:clearance}
\end{equation}
with fixed body radius $\rho=4.5$ mm. Point-to-segment projection computes
this distance without sampling along a segment. The body is continuous in
space under this polygonal definition, but the actual robot surface is unknown.

\subsection{Bounded smooth activation and refinement}
We represent a one-second command by
\begin{equation}
u(t)=\sum_{k=0}^{11}B_{k,11}(t/T)c_k,\qquad T=1\;\mathrm{s}.
\label{eq:command}
\end{equation}
The first three controls equal $u_s$ and the last three equal $u_g$.
After every update, the six free controls are projected onto $\mathcal U$.
The convex-hull property keeps all activations in the box. Because endpoint
first and second control differences vanish, $u'(0)=u''(0)=u'(T)=u''(T)=0$.
The command has a $C^2$ extension to constant endpoint holds.
This algebraic property concerns activation, not the robot's dynamic response.

A roadmap connects the first 4,096 entries of the seeded training permutation
by Euclidean activation distance. Its edges are the union of directed
$k=20$ nearest-neighbor relations, with duplicates removed.
Each query tests edge activations
at fractions $0,0.25,0.5,0.75,1$ using~\eqref{eq:clearance} with 0.5 mm
margin. Positive edge costs are activation distances. GPU shortest-path
relaxation finds a route; index reconstruction runs on the CPU. We initialize
12 controls by piecewise-linear interpolation at continuous route indices
$q(L-1)/11$, $q=0,\ldots,11$, for $L$ route vertices, then overwrite the
first and last three controls with the endpoints. This is a configuration
roadmap, not a reproduction of published shape-space graph scores.

At 129 uniformly spaced times, Adam minimizes
\begin{equation}
\begin{aligned}
\mathcal L={}&\frac{1}{129}\sum_i\left[\frac{m-\widehat c(u(t_i))}{10^{-3}\,\mathrm{m}}\right]_+^2\\
&+\frac{0.01}{10^3\cdot129}\sum_i\|u'''(t_i)\|_2^2,
\end{aligned}
\label{eq:loss}
\end{equation}
where $m=1.5\times10^{-3}$ m, the learning rate is 0.03, and the update
budget is 200. Adam uses $(\beta_1,\beta_2)=(0.9,0.999)$, $\epsilon=10^{-8}$,
zero weight decay and no AMSGrad. In-place clamping after each step preserves
its moments. Analytical jerk is the degree-8 Bernstein polynomial with
coefficients $(990/T^3)\Delta^3c_k$. The clearance term uses automatic
subgradients of the minimum and hinge. These settings were fixed before
the primary evaluation without a development search. The 1 mm excess of
$m$ over the gate threshold is a design buffer, not an error bound;
129 times form a $2^7+1$ dyadic grid. Secondary sensitivity tests examine
these choices. The sampled objective proposes a candidate; acceptance is separate.

\subsection{A continuous predicted-clearance bound}
Coefficient differences in~\eqref{eq:shape} bound shape derivatives. For
activation coordinate $k$, node $j$ and Cartesian component $h$, define
\begin{equation}
D_{kjh}=\frac{d}{1.67}\max_{\boldsymbol\alpha}
\left|A_{\boldsymbol\alpha+e_k,j,h}-A_{\boldsymbol\alpha,j,h}\right|.
\label{eq:derivative}
\end{equation}
The maximum runs over valid adjacent coefficients. Differentiating a Bernstein
map gives a lower-degree Bernstein map of these differences, so
$|\partial\widehat r_{j,h}/\partial u_k|\le D_{kjh}$ throughout $\mathcal U$.

De Casteljau subdivision gives controls $c^I$ for any time interval $I$.
Set $\ell_k=\min_q c^I_{q,k}$, $v_k=\max_q c^I_{q,k}$,
$\bar u=(\ell+v)/2$ and $\delta=(v-\ell)/2$. Every command on $I$
lies in this activation box. A node displacement is bounded by
\begin{equation}
\|\widehat r_j(u(t))-\widehat r_j(\bar u)\|_2\le
E_j^I:=\left\|\sum_{k=1}^3 D_{kj:}\delta_k\right\|_2.
\label{eq:nodebound}
\end{equation}
To see this, integrate each Cartesian partial derivative along the straight
line from $\bar u$ to $u(t)$, take componentwise absolute bounds, then take
the Euclidean norm. The line remains in $\mathcal U$.

Points at the same interpolation fraction on a segment differ by at most
$\max(E_j^I,E_{j+1}^I)$. Distance to a fixed point is 1-Lipschitz, giving
\begin{align}
b_I=\min_{j<100}\{&\operatorname{dist}(p,[\widehat r_j(\bar u),\widehat r_{j+1}(\bar u)])
\nonumber\\[-1mm]
&-a-\rho-\max(E_j^I,E_{j+1}^I)\}\le\inf_{t\in I}\widehat c(u(t)).
\label{eq:bound}
\end{align}
The condition $b_I\ge\eta$ for a partition covering $[0,T]$ is sufficient for
predicted clearance of at least $\eta$ at every time and every body point.
This derivation assumes exact arithmetic and the specified learned geometry.

The implementation starts with $I=[0,T]$ and $\eta=0.5$ mm. It removes
intervals whose bounds pass, bisects the remainder, and stops at depth 16.
A midpoint on a remaining command with clearance below $\eta$ rejects the
candidate immediately. Any unresolved interval at the depth limit also causes
rejection. All bound calculations use FP64 and subtract a $10^{-9}$ m
numerical cushion. This is not a directed-rounding verification of the
floating-point implementation. Global derivative bounds can be conservative,
but subdivision reduces activation-box widths without changing the trajectory.

\subsection{What the bound does and does not cover}
If true nodal geometry had a uniform error bound $e$, if radius error were
bounded by $e_\rho$, and if tracking displaced the body by at most $e_{\rm tr}$,
then~\eqref{eq:bound} would imply true clearance at least
$b_I-e-e_\rho-e_{\rm tr}$. None of these uniform physical bounds is supplied
by the archive. Random-state residual quantiles do not bound errors at controls
adaptively selected by optimization. We report those quantiles as model
diagnostics and make no conformal or physical trajectory-coverage claim.

%% file: figures/concept_tikz.tex
\begin{tikzpicture}[x=1cm,y=1cm,>=Stealth,font=\sffamily\footnotesize,
 box/.style={draw=ink!45,rounded corners=1.5pt,align=center,minimum height=1.05cm,text width=2.75cm,inner sep=5pt},
 arrow/.style={->,draw=ink!70,line width=.7pt}]
\fill[navy!5,rounded corners=2pt] (-.1,-.72) rectangle (3.05,1.27);
\fill[teal!5,rounded corners=2pt] (3.35,-.72) rectangle (10.04,1.27);
\fill[navy!5,rounded corners=2pt] (10.34,-.72) rectangle (16.8,1.27);
\node[anchor=west,font=\sffamily\bfseries\scriptsize,text=navy] at (0,1.08) {TRAIN SHAPE MAP};
\node[anchor=west,font=\sffamily\bfseries\scriptsize,text=teal!80!black] at (3.45,1.08) {PROPOSE A SMOOTH COMMAND};
\node[anchor=west,font=\sffamily\bfseries\scriptsize,text=navy] at (10.44,1.08) {CHECK THE ENTIRE TIME INTERVAL};
\node[box,fill=white] (fit) at (1.47,.25) {Bernstein shape map\\$u\mapsto\widehat r_{1:100}(u)$};
\node[box,fill=white] (route) at (4.98,.25) {Configuration roadmap\\initialize 12 controls};
\node[box,fill=white] (refine) at (8.42,.25) {Whole-body refinement\\$C^2$ endpoint holds};
\node[box,fill=white,text width=2.65cm] (bound) at (11.96,.25) {Shape derivative bounds\\$D\;\to\; E^I\;\to\; b_I$};
\node[box,fill=white,text width=2.65cm] (gate) at (15.24,.25) {All intervals: $b_I\ge\eta$?\\accept / subdivide / reject};
\draw[arrow] (fit)--(route);\draw[arrow] (route)--(refine);\draw[arrow] (refine)--(bound);\draw[arrow] (bound)--(gate);
\node[font=\sffamily\scriptsize,text=ink!80] at (1.47,-.48) {independent data split};
\node[font=\sffamily\scriptsize,text=ink!80] at (6.7,-.48) {sampled loss proposes the candidate};
\node[font=\sffamily\scriptsize,text=ink!80] at (13.55,-.48) {continuous predicted geometry; finite check budget};
\end{tikzpicture}

%% file: results.tex
\section{Experimental Results}
\begin{figure*}[t]\centering
\includegraphics[width=.96\textwidth]{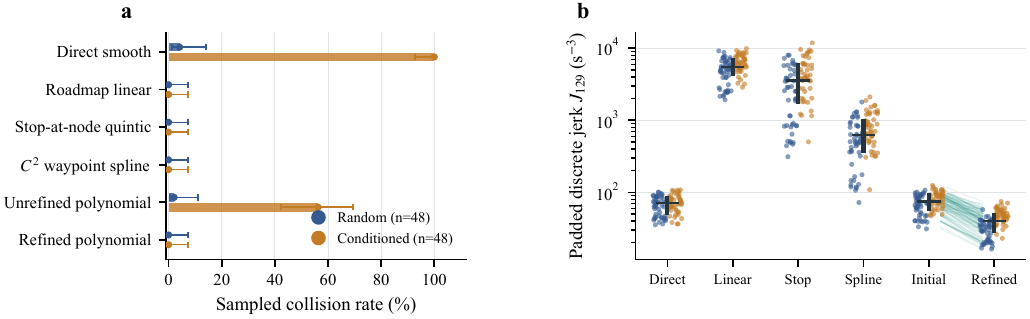}
\caption{\textbf{Baseline comparison ($n=48$ per condition).}
\textbf{(a)} Sampled collision rates with 95\% Wilson intervals.
\textbf{(b)} Execution jerk $J_{129}$ (log scale; points show individual runs,
crosses denote pooled medians/IQRs, green lines connect unrefined and refined pairs).}
\label{fig:comparison}\end{figure*}
\subsection{Data provenance and scene banks}
The external archive contains 100,000 activation--shape pairs with three
activations and 100 three-dimensional nodes. These are interpolated static
configurations, not independent physical experiments. A seeded permutation
(20261023) assigns 64,000 pairs to training, 8,000 to validation, 8,000 to an
unused holdout and 20,000 to testing. The reserved holdout is unused; no calibration step is performed. No upstream checkpoint, normalizer or split is used.
Validation selects degree 6 from degrees 3--6. Test coordinate RMSE is
0.0112 mm; maximum nodal error has median 0.0226 mm, 99th percentile
0.179 mm and maximum 0.792 mm. This measures interpolation within the archive.
The main 128-scene bank (seed 20261024) has 64 random and 64 conditioned
single-sphere scenes. Random centers are uniform on
$[-45,45]\times[-45,45]\times[15,80]$ mm. Conditioned centers use node
$j\in\{46,\ldots,95\}$, uniformly selected, at activation $(u_s+u_g)/2$,
plus independent Cartesian offsets uniform on $[-1,1]$ mm. Radii are uniform
on $[3,6]$ mm. Endpoints are library vertices with activation distance at
least 0.6 and predicted clearance at least 2 mm. Thus this bank bypasses
endpoint connection. Zero-based IDs divisible by four are development,
leaving 96 evaluation scenes, 48 per class. Routes have 4--15 edges
(median 10, IQR 8--12); 61/96 have fewer than 12 vertices.

\subsection{Matched baselines and metrics}
All six methods share endpoints and $T=1$ s. Direct smooth uses
$c_k=u_s+(k/11)(u_g-u_s)$ for $k=3,\ldots,8$, with repeated endpoint
controls and no optimization. Roadmap linear and stop-at-node quintic execute
the same route with equal edge times; the latter uses
$10\tau^3-15\tau^4+6\tau^5$ and stops at every node. The new quintic spline
passes through those waypoints with edge times proportional to activation
distance. A convex quadratic program minimizes integrated squared jerk,
subject to $C^2$ knot continuity, zero endpoint velocity/acceleration and
segment Bernstein controls in $\mathcal U$. Interior stops are not imposed.
All 96 splines solved successfully without control-box violation. Knot
velocity and acceleration mismatches are below $4\times10^{-11}$ s$^{-1}$
and s$^{-2}$, respectively.
The unrefined and refined degree-11 polynomials use the same initial controls,
before and after Adam. Their comparison isolates the optimization updates;
the waypoint-preserving spline has a different geometric constraint.

Every command is evaluated at 2,049 times in FP64 with exact distances to
all 99 segments.
For jerk, sample 129 times with $\Delta t=T/128$, then pad three constant
copies at each endpoint to obtain 135 activation vectors $x_i$. We report
\begin{equation}
J_{129}=\left[\frac1{132}\sum_{i=0}^{131}
\left\|\frac{x_{i+3}-3x_{i+2}+3x_{i+1}-x_i}{\Delta t^3}\right\|_2^2\right]^{1/2}.
\label{eq:jerkmetric}
\end{equation}
This differs from the analytical 129-time penalty in~\eqref{eq:loss}.
Linear execution has derivative jumps, so its discrete jerk depends on the
grid. All command evaluations and reported differences use FP64 here;
optimization remains FP32. Retiming changes jerk as $T^{-3}$.

\input{metrics_table}

\subsection{Refinement, clearance and sampling}
Relative to its own initialization, refinement reduces median paired
$J_{129}$ by 49.66\% (stratified paired bootstrap 95\% interval
47.70--51.76\%, 10,000 resamples). Jerk falls in 95/96 scenes
(two-sided sign test $P=2.45\times10^{-27}$). The reduction is 50.52\%
and 50.96\% at 257 and 513 samples, and 51.39\% using integrated analytical
jerk. Thus the direction persists across these measurements. The 98.82\%
reduction against stop-at-node quintic execution is a secondary timing
comparison, not the isolated Adam effect.
Unrefined candidates have 28 sampled collisions: one random and 27
conditioned. Refinement removes these in this bank. Direct smooth collides
in 2/48 random and 48/48 conditioned scenes. The spline has no sampled
collisions, but five conditioned paths fall below 0.5 mm
(Table~\ref{tab:metrics}, Fig.~\ref{fig:comparison}). Median refined jerk is
30.44 and 47.87 s$^{-3}$ in the two classes; worst sampled clearances are
1.384 and 1.151 mm. The gate accepts 48/48 in each class. Its smallest
accepted bound is 0.5003 mm. The minimum sampled-clearance minus bound gap
is 0.6492 mm on the 96 evaluation scenes; this is not a universal
conservatism constant. Zero collisions in 96 gives a Wilson 95\% upper
bound of 3.85\%, conditional on this generated bank.

\begin{figure*}[t]\centering
\includegraphics[width=.92\textwidth]{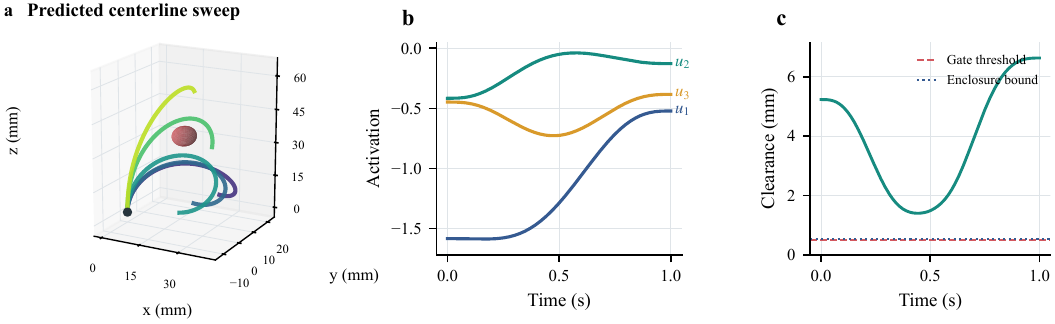}
\caption{\textbf{Trajectory rollout in an obstacle environment.}
\textbf{(a)} 3D predicted swept centerlines past a spherical obstacle.
\textbf{(b)} $C^2$ activation controls.
\textbf{(c)} Continuous predicted clearance profile relative to the gate threshold
and interval bound. (See Video~S1.)}
\label{fig:trajectory}\end{figure*}

On the same unrefined evaluation candidates, three- and five-time checks
accept seven and five paths with dense-check collisions. Nine-time checks
accept no colliding paths, but one accepted path misses the requested margin.
At 17 or more times, all 62 sample-accepted paths pass the dense margin
check. The interval rule accepts 61, rejects 34 by a threshold witness and
leaves one unresolved at depth 16. Fine sampling does not fail on this bank;
it also does not provide the interval condition.
A continuous animated rollout of the baseline collision, the false-accept
sampling case, and the interval-gate acceptance for the conditioned scenes
is provided in Supplementary Video~S1.

\subsection{Margin and endpoint sensitivity}
Secondary, post hoc analyses retain the original settings as primary. Hinge margins
$m\in\{0.5,1.0,1.5\}$ mm generate candidates on the same routes with the
same 200 updates. Each frozen candidate set is checked at depths 12, 16 and
20 with fixed $\eta=0.5$ mm. At $m=0.5$ mm, 50/96 pass at every depth;
46 have threshold witnesses, although none has sampled penetration.
At $m=1.0$ mm, acceptance rises from 87/96 at depth 12 to 96/96 at depths
16 and 20. The nine unresolved cases comprise one random and eight
conditioned scenes. The worst sampled clearance is 0.871 mm. Thus the
old observed 0.649 mm gap does not imply rejection of every path below
1.15 mm. At $m=1.5$ mm, all 96 pass at every tested depth.
No run reaches the 262,143-interval evaluation cap; the primary controls
match exactly on repetition.

A separate endpoint bank (seed 20261030) uses 96 eligible test-split
endpoint pairs, 48 per class, excluding library vertices. Each endpoint
connects to its 20 nearest library vertices through the same five-point edge
rule. Failed connections are not resampled. All 96 connect and pass the
final polynomial gate, with no dense-check collisions; the worst sampled
clearance is 1.328 mm. Full sequential latency, including connectors, has
median 2.025 s and p95 2.155 s. These results test within-archive endpoint
interpolation, not new physical conditions; they are separate from the
original paired bank.

\subsection{Computational cost and numerical checks}
Experiments use a GTX 1060 (6 GB), PyTorch 2.5.1 and CUDA 12.1; the spline
uses SciPy 1.15.3 SLSQP in FP64 (tolerance $10^{-11}$, at most 1,000 solver
iterations). Model fitting, final audits and interval
bounds use FP64. Optimization uses eager FP32 CUDA without a mixed-precision
speedup claim. Offline graph construction is excluded from online latency.
We time all 96 main-bank evaluation queries individually, with three
repetitions and fixed class-interleaved orders. The total pass includes edge
filtering, routing, transfer/reconstruction, initialization, refinement and
the gate. A separate profiling pass adds synchronization at stage boundaries
(Table~\ref{tab:timing}). Its stage medians need not sum to a median total.
\input{timing_macros}
\TimingResults
Refinement dominates the profiled cost: its pooled stage median is 1.610 s,
compared with 0.324 s for edge filtering and 47.3 ms for the gate.
\input{timing_table}

\begin{figure*}[t]\centering
\includegraphics[width=.94\textwidth]{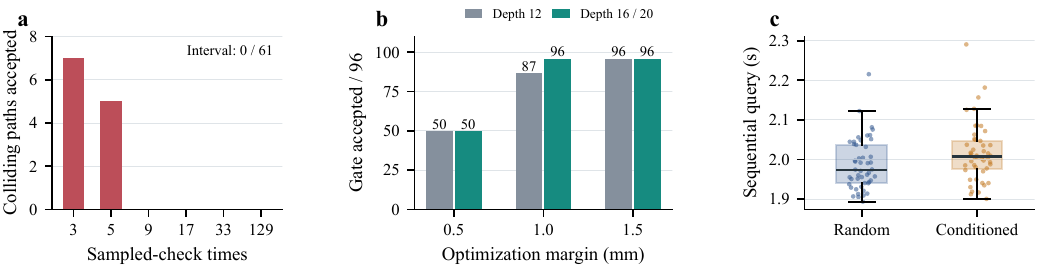}
\caption{\textbf{Sensitivity and verification analysis.}
\textbf{(a)} Colliding paths accepted under discrete time checks versus interval
verification (0 colliding / 61 accepted).
\textbf{(b)} Verification rate across clearance margins and bisection depths.
\textbf{(c)} End-to-end query times across conditions.}
\label{fig:verification}\end{figure*}

The 4,096-state derivative spot check stayed below the
\mbox{coefficient} bounds (maximum ratio 0.9976). De Casteljau subdivision reproduced
the command within $1.11\times10^{-15}$ activation units. We also verify
the $C^2$ spline's endpoint holds, control bounds, and continuity, as well as
the completeness of accepted interval partitions. These implementation checks
support, but do not replace, the
exact-real derivation.

%% file: metrics_table.tex
\begin{table}[t]
\centering
\caption{Trajectory performance benchmark ($n=96$).
R/C: collisions in Random/Conditioned tasks (out of 48).
$J_{129}$: median jerk. Clearance: minimum sampled signed tube clearance to obstacles.}
\label{tab:metrics}
\small\setlength{\tabcolsep}{3pt}
\begin{tabular}{@{}lrrrr@{}}\toprule
Method & R & C & $J_{129}$ (s$^{-3}$) & mm\\\midrule
Direct smooth & 2/48 & 48/48 & 71.24 & -10.168 \\
Roadmap linear & 0/48 & 0/48 & 5521.47 & 0.502 \\
Stop-at-node quintic & 0/48 & 0/48 & 3548.78 & 0.502 \\
$C^2$ waypoint spline & 0/48 & 0/48 & 626.53 & 0.304 \\
Unrefined polynomial & 1/48 & 27/48 & 74.85 & -2.887 \\
Refined polynomial & 0/48 & 0/48 & 40.18 & 1.151 \\
\bottomrule\end{tabular}
\end{table}

%% file: timing_macros.tex
\newcommand{\TimingResults}{
Across per-query repetition medians, total latency is 1.995 s
(p95 2.126 s). Random and conditioned medians are 1.973 and 2.008 s,
with p95 values 2.079 and 2.147 s. All 288 total-pass runs connect and
pass the gate. These measurements place the sequential pipeline in the
offline or quasi-static planning regime, rather than high-frequency reactive control.
}

%% file: timing_table.tex
\begin{table}[t]\centering
\caption{Latency breakdown (median / p95 in ms, $n=48$ per condition).
Stage timings include profiling sync overhead; total end-to-end latency is
measured separately in an uninstrumented run.}
\label{tab:timing}\small\setlength{\tabcolsep}{4pt}
\begin{tabular}{@{}lrr@{}}\toprule
Stage & Random & Conditioned\\\midrule
Filter edges & 325.5/358.1 & 322.3/351.7\\
GPU routing & 5.2/5.8 & 5.3/6.0\\
Transfer/reconstruct & 0.2/0.2 & 0.2/0.3\\
Initialize & 0.5/0.5 & 0.4/0.6\\
Refine & 1609.6/1735.0 & 1609.0/1703.2\\
Interval gate & 33.3/43.5 & 57.1/65.8\\
\midrule Total (separate pass) & 1973/2079 & 2008/2147\\
\bottomrule\end{tabular}\end{table}

%% file: discussion.tex
\section{Discussion and Limitations}
The controlled ablation separates optimization from adopting a smooth
parameterization. The stop-at-node quintic comparison combines changes in
parameterization and optimization; the unrefined polynomial already has low
jerk but often collides. Refinement lowers paired jerk in 95/96 cases while
repairing sampled clearance. The waypoint spline avoids imposed stops but
can miss the clearance margin. These comparisons concern one-second commands,
not an intrinsic smoothness score for an untimed route.

The enclosure's coefficient identities, convex hulls, subdivision and
proposal/acceptance architecture are established tools. Their explicit
coupling for a fitted deforming-body map is the contribution evaluated here.
Feature count grows as $(d+1)^m$ with $m$ actuators; these results establish
behavior for three inputs, not high-dimensional scalability. Dynamic contact
constraints~\cite{wong}, mechanical derivatives~\cite{derivatives} and physical
shape/force feedback~\cite{precise} address capabilities absent here.

The random and conditioned scene classes are constructed tests with one static
sphere. Held-out endpoints remove the graph-vertex restriction but retain the
same interpolated archive. New materials, loads, actuator histories, multiple
obstacles and self-collision remain untested. The fixed-radius 99-segment
polygon does not bound the unknown physical surface or centerline between
supplied nodes. Global derivative bounds can be conservative, but their
observed early-stopping gap is not an irreducible clearance loss.
FP64 with a cushion is not directed-rounding verification. Physical operation
would require uniform bounds on model, radius and tracking errors, actuator
limits and a safe response to refusal. Neither lower RMSE nor zero sampled collisions supplies
those requirements. Independent mechanical evaluation and hardware tracking
remain the next tests of physical applicability.

%% file: conclusion.tex
\section{Conclusion}
A fitted Bernstein shape map couples smooth activation refinement with
analytical bounds on continuous predicted clearance. Against the same
unrefined polynomial, refinement gives 49.66\% median paired jerk reduction
and removes 28 sampled collisions across 96 scenes. The non-stopping spline
provides a complementary comparison while retaining every waypoint.
Margin and depth tests show that the observed bound gap is not a fixed
clearance loss. Held-out endpoint queries extend evaluation beyond graph
vertices within the same archive. Sequential planning operates in the offline
regime (median 2.00 s), with refinement dominating the computational cost.
Physical collision avoidance still requires
validated geometry, radius and tracking-error bounds. Faster refinement and
independent mechanical evaluation are therefore needed before physical use.

\section*{Data Availability}
The dataset is from Veil et al.~\cite{veilgraph}. Code, data, results,
and Supplementary Video~S1: \url{https://github.com/Jahan091/Bernstein-Soft-Robot-Planner}.

%% file: acknowledgment.tex
\section*{Acknowledgment}
This work was supported by RIF (Department of Electronic Engineering),
Maynooth University, Ireland. The author gratefully
acknowledges the technical support of John Maloco and Denis Buckley of
the Department of Electronic Engineering, Maynooth University,
Ireland.